\documentclass[letterpaper]{article} 
\usepackage{aaai2027} 
\usepackage[hyphens]{url} 
\usepackage{graphicx} 
\usepackage{natbib} 
\usepackage{caption} 

\usepackage{xcolor}
\usepackage{amsmath,amssymb}
\usepackage{booktabs}
\usepackage{multirow}
\usepackage{array}
\usepackage{algorithm}
\usepackage{algorithmic}

\newcommand{\methodname}{\textsc{ActView}}

\newcommand{\Expand}{\textsc{Expand}}

\title{ActView: Policy-Controlled Evidence Exposure for Knowledge Graph Agents}
\author{Yifeng Chen}
\affiliations{
    Independent Researcher\\
    chenyf08@bu.edu
}

\begin{document}
\maketitle

\begin{abstract}
Knowledge-graph agents often retrieve more relations or
entities than can fit in the model prompt. Most systems expose
only a fixed subset of the retrieved information and discard
the rest. This can hide evidence needed for the next reasoning
step and can produce incorrect computations when a displayed
preview is treated as the complete result. We call this
mismatch between what the model sees and what the backend
stores the observation--execution gap. ActView addresses this
gap by separating evidence exploration
from graph execution. The model progressively explores a
structured view of the available relations, while the backend
always applies selected operations to complete intermediate
results. We also transform benchmark programs into training
interactions that include the required exploration steps and
verify that these interactions can be executed correctly on
the knowledge graph. Across fixed 1,000-question evaluations,
ActView achieves
exact-match scores of 87.5 on CWQ, 92.2 on WebQSP, 91.3
on GrailQA, and 90.0 on KQA Pro. Compared with matched
fixed-view baselines, ActView improves by 13.1 points on
CWQ and 17.5 points on KQA Pro. Across all four
benchmarks, it converts 98.2--99.8\% of source programs
into valid training interactions. Its advantage grows as
backend results become larger, while total token usage
decreases.
\end{abstract}

\begin{links}
    \link{Project repository}{https://github.com/esen113/ActView}
\end{links}

\section{Introduction}
\label{sec:intro}

Tool-augmented language models answer knowledge-intensive
questions by retrieving external evidence and selecting
executable actions. Knowledge graphs are attractive backends
because their typed entities and relations support
deterministic, auditable multi-step operations. A common KG
agent repeatedly retrieves candidate relations or entities,
places a bounded representation of the result in the prompt,
and asks the language model to select the next graph
operation
\cite{sun2024think,luo2024reasoning,chen2024plan,
jiang2025kgagent,chen2026graph}.

When a retrieval result exceeds the available context,
existing systems typically expose a fixed relation list and a
small preview of the retrieved entities. This \emph{fixed
view} is selected before the model knows which evidence its
next decision will require. It can therefore fail in two ways.
First, a relation needed for the next action may exist in the
backend but be absent from the prompt. Second, if the
displayed entity preview is later treated as the complete input
to a graph operation, the system computes over only part of
the retrieved result. We call this mismatch between bounded
model-visible evidence and complete backend state the
\emph{observation--execution gap}.

ActView addresses this gap by separating what the model
inspects from what the backend computes. Relations available
from a backend result are organized into a reusable hierarchy,
and the model progressively opens only the branch relevant to
its next decision. Once a concrete relation becomes visible,
the backend executes the selected operation over the complete
stored result. Every newly produced result is exposed through
the same interface, allowing multi-step reasoning without
serializing all intermediate entities.

This interaction interface also changes how training
supervision must be constructed. Benchmark datasets provide
executable programs that specify which graph operations
produce an answer, but they do not specify the observation
steps needed to make each operation available to a
bounded-view agent
\cite{talmor2018web,yih2016value,gu2021beyond,
jiang2025kgagent,chen2026graph}. Building on prior
program-to-plan compilation, our compiler inserts the
required \textsc{Expand} actions before each graph operation.
It then retains a trajectory only when every target action is
supported by the prompt available at that step and the full
trajectory re-executes correctly on the KG.

The online interface requires a stable organization of
relations, rather than a particular KG naming convention.
The CWQ, WebQSP, and GrailQA experiments use Freebase,
whose structured relation identifiers provide a deterministic
way to construct the hierarchy. To test whether ActView
depends on this convention, we additionally evaluate KQA
Pro, a benchmark over a Wikidata-derived knowledge base
\cite{cao2022kqapro}. For KQA Pro, a fixed LLM constructs
the relation hierarchy once from relation labels, after which
the mapping remains unchanged throughout compilation,
training, and inference. On matched development questions,
ActView improves exact match from 72.5 to 90.0, providing
evidence that the interface remains effective across KG
schemas and hierarchy-construction methods.

Our contributions are:

\begin{itemize}
\item \textbf{Policy-controlled KG interaction.}
We formulate the observation--execution gap between bounded
model-visible evidence and complete backend state, and
introduce ActView, which progressively exposes relation
evidence while preserving exact execution over complete
intermediate results.

\item \textbf{Active-view supervision.}
We extend program-to-plan compilation with the observation
actions required by the ActView interface. The resulting
trajectories are retained only when their target actions are
supported by the decision-time prompts and their execution
can be reproduced on the KG.

\item \textbf{Cross-KG validation.}
We conduct controlled experiments across four benchmarks
and two catalog-construction regimes: deterministic
Freebase hierarchies and an independently induced KQA Pro
hierarchy. ActView improves matched fixed-view variants,
converts more than 98\% of executable programs into valid
training interactions, and provides larger gains as backend
state grows while reducing cumulative token usage.
\end{itemize}
\section{Task Setup and the Observation--Execution Gap}
\label{sec:problem}

\subsection{Bounded-View KG Interaction}

Let $\mathcal G=(\mathcal E,\mathcal R,\mathcal F)$ be a knowledge graph, where $\mathcal E$ is the set of entities, $\mathcal R$ is the set of directed relation types, and $\mathcal F\subseteq\mathcal E\times\mathcal R\times\mathcal E$ is the set of factual triples.
Let $q$ be a natural-language question.
During reasoning, the backend produces intermediate entity sets.
We denote the $i$-th complete backend result by $S_i\subseteq\mathcal E$ and assign it a short state identifier $i$.
At reasoning step $t$, the model receives a prompt $V_t$ containing the question, the interaction history, visible state identifiers, and a bounded representation of their associated graph evidence.
The model may request more evidence, execute a graph operation, or return an answer.
The model acts only on information present in $V_t$, while the backend may retain complete results that are not fully serialized in the prompt.

\subsection{Failure Modes and Design Requirements}

For a backend result $S_i$, let $\mathcal R(S_i)\subseteq\mathcal R$ denote the union of incoming and outgoing relation types incident to any entity in $S_i$.

\paragraph{Evidence omission.}
A relation required by the next action may exist in the backend,
\[
r^\star\in\mathcal{R}(S_i),
\]
but be absent from the prompt.
Retrieval has succeeded, yet the model cannot select the required action.

\paragraph{Execution distortion.}
For a large result $S_i$, the prompt may show only a preview $\widehat S_i\subset S_i$.
For an execution operator $o$, let $\operatorname{Exec}_{\mathcal G}(S,o)$ denote the result of applying $o$ to entity set $S$ on $\mathcal G$.
If the displayed preview is incorrectly used as the execution input, then in general
\[
\operatorname{Exec}_{\mathcal G}(\widehat S_i,o)
\neq
\operatorname{Exec}_{\mathcal G}(S_i,o).
\]
For a relation hop in direction $d\in\{\mathrm{out},\mathrm{in}\}$,
\[
\operatorname{Hop}_{\mathcal G}(\widehat S_i,r,d)
\subseteq
\operatorname{Hop}_{\mathcal G}(S_i,r,d),
\]
unless the omitted entities contribute no additional $r$-neighbors in direction $d$.

These failures imply three design requirements.
First, the model-visible evidence must fit within the available context.
Second, every identifier and relation explicitly used by an action must be visible when that action is selected.
Third, graph operations must execute over complete backend results rather than their displayed previews.
We call a view \emph{decision-sufficient} when it contains every symbolic argument required by the next action.
Here, symbolic arguments include state identifiers, relations, classes, and attributes explicitly written in an action.
Under this decision-time visibility requirement, if a required relation is absent from the prompt, the agent cannot issue a grounded execution action until its observation has been updated.
ActView performs this evidence-acquisition step explicitly through \textsc{Expand}.
\section{\methodname: Progressive Relation Views with Exact Execution}
\label{sec:method}

\subsection{System Overview}

\begin{figure*}[t]
    \centering
    \includegraphics[width=\textwidth]{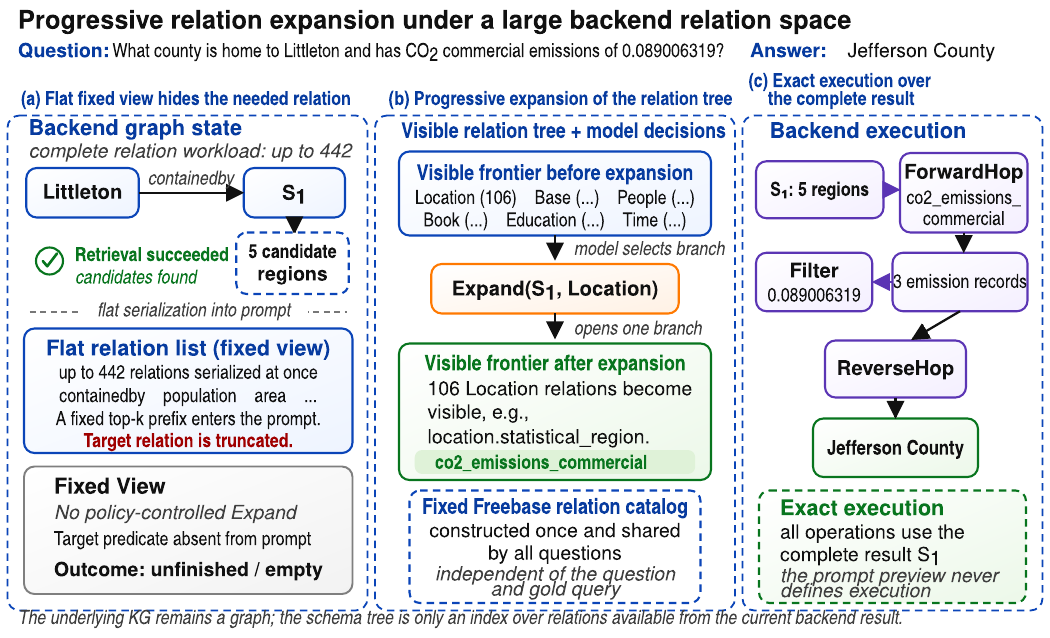}
    \caption{A real CWQ case study of progressive relation-tree expansion and exact execution. Retrieving regions containing Littleton produces a backend result $S_1$ with five candidate regions, while the trajectory encounters up to 442 backend relations. The target predicate is present in the backend graph but absent from the prompt before \Expand{} opens the \texttt{Location} branch of the fixed relation catalog. The model then selects \texttt{co2\_emissions\_commercial}; exact execution, value filtering, and traceable reverse traversal identify \emph{Jefferson County}. The Freebase relation catalog used in this experiment is constructed once and is independent of the question and gold query; non-semantic formatting retries are omitted.}
    \label{fig:overview}
\end{figure*}

ActView answers a question through an iterative \textsc{Expand}--Execute--\textsc{Finish} loop.
At each step, the backend maintains one or more complete results $S_i$.
The prompt shows a short state identifier, a summary of each result, and the relation categories currently available from it.

The model can take three types of actions.
\textsc{Expand} opens one visible relation category without traversing the KG.
An execution action applies a visible relation or set operation to the complete backend result and registers its output as a new result.
\textsc{Finish} returns the answer.
The model decides which evidence to inspect and which operation to invoke; the KG engine performs the complete set computation required by that operation.

This decomposition is deliberate.
A fixed-view agent must make a single high-branching choice from the relations selected in advance, whereas ActView replaces that choice with a sequence of smaller decisions, each supported by the relation evidence currently shown to the model.

An execution action creates a new result, and the same loop then repeats.
Because every entity-valued output re-enters the same interface, multi-step reasoning does not require a different interaction protocol for singleton entities and large intermediate sets.
The model refers to the result through its state identifier rather than serializing or reproducing all of its members.
We call the categories and concrete relations currently shown in the prompt the \emph{visible frontier}.

Thus, \textsc{Expand} controls what relation evidence enters the prompt, while execution controls what the backend computes.
Figure~\ref{fig:overview} illustrates one iteration of this loop.

\subsection{Relation Catalog and Result-Specific Trees}
\label{sec:relation-tree}

A \emph{relation catalog}, denoted by $\mathcal C$, is a global, fixed mapping from every KG relation to a category path.
For a particular backend result $S_i$, the backend first collects its complete outgoing or incoming relation inventory:
\begin{equation}
\mathcal R_d(S_i)=
\operatorname{Unique}
\left(
\bigcup_{e\in S_i}\operatorname{Rel}_d(e)
\right),
\label{eq:result-relations}
\end{equation}
Here, $d\in\{\mathrm{out},\mathrm{in}\}$ and $\operatorname{Rel}_d(e)\subseteq\mathcal R$ is the set of relation types incident to entity $e$ in direction $d$.
Projecting this inventory onto the global catalog produces a result-specific \emph{relation tree}:
\begin{equation}
T_d(S_i)=
\operatorname{Project}
\bigl(\mathcal R_d(S_i),\mathcal C\bigr).
\label{eq:pruned-tree}
\end{equation}
$\operatorname{Project}(I,\mathcal C)$ prunes the global catalog to the category paths whose leaf relations belong to inventory $I$.
The visible frontier defined above is the part of $T_d(S_i)$ currently shown to the model.

Freebase represents knowledge through typed entities and relations \cite{bollacker2008freebase}.
In our Freebase dump, we construct $\mathcal C_{\mathrm{FB}}$ by deterministically parsing dot-separated relation identifiers into category paths.
For example, \texttt{people.person.place\_of\_birth} maps to \textsc{People} $\rightarrow$ \textsc{Person} $\rightarrow$ \textsc{Place of Birth}.
Each relation is assigned to one fixed path.
Oversized categories are recursively divided or paginated; we use a leaf budget of eight relations and a maximum depth of four.

ActView is agnostic to catalog source but requires the mapping
to remain fixed across compilation, training, and inference.
For KQA Pro, a fixed LLM assigns each global relation label to
one category path once offline; the resulting mapping is frozen
before trajectory compilation.

The tree is only an index over the underlying KG.
It replaces one broad relation-selection decision with a sequence of smaller, coarse-to-fine choices.

\subsection{Progressive Relation Expansion}
\label{sec:expand}

Given a visible category $c$, the model may invoke
\begin{equation}
\operatorname{Expand}(S_i,c,d)
\end{equation}
to reveal the next level of that category for result $S_i$ and direction $d$.
The updated frontier may contain finer subcategories or a bounded block of concrete relations.
If the branch remains large, it may be expanded again.

\Expand{} changes only the relation information shown in the next prompt.
It does not traverse the KG, modify $S_i$, or produce a new entity result.
A concrete relation may be used by an execution action only after it appears in the visible frontier.

\subsection{Exact Execution over Complete Results}
\label{sec:exact-execution}

Once relation $r$ is visible, the backend computes
\begin{equation}
S_j=
\operatorname{Hop}_{\mathcal G}(S_i,r,d).
\label{eq:exact-hop}
\end{equation}
over the complete result $S_i$.
The resulting entity set is registered under a fresh state identifier $j$.
The prompt may display a small preview to help the model understand the result, but that preview is never used as an operator input.
The same rule applies to filtering, intersection, difference, ordering, and aggregation.

Progressive expansion determines which relation evidence the model sees; exact execution preserves the semantics of the graph computation.
Internally, a result may be stored explicitly or as a replayable expression so that later actions can be verified.

\section{Training \methodname}
\label{sec:compiler}

\subsection{Program-to-Interaction Compilation}

This is not a direct linearization of the executable query \cite{jiang2025kgagent,chen2026graph}: the compiler must also synthesize the observation actions that make each graph operator legal from the agent's current prompt.

Benchmark executable queries \cite{talmor2018web,yih2016value,gu2021beyond} specify which graph operations produce the answer, but they assume a global view of the KG.
They do not specify how a bounded-view agent makes each required relation visible.

For every required relation, our compiler follows its fixed catalog path, inserts the missing \Expand{} actions, and emits the graph operation only after the relation is visible.
Each entity-valued output is registered as a new backend result for subsequent steps.

\begin{algorithm}[t]
\caption{Program-to-interaction compilation}
\label{alg:compiler}
\begin{algorithmic}[1]
\REQUIRE question $q$, executable query $p$, KG $\mathcal G$
\STATE normalize $p$; initialize source results and trajectory
\FOR{each operator $u$ in execution order}
  \STATE resolve backend result $S_i$
  \STATE get required relation $r$ and direction $d$
  \FOR{hidden $c$ on $r$'s catalog path}
    \STATE apply \Expand$(S_i,c,d)$
  \ENDFOR
  \STATE execute the graph operation over complete $S_i$
  \STATE register entity-valued outputs as backend results
\ENDFOR
\STATE emit \textsc{Finish}; certify and retain the trajectory
\end{algorithmic}
\end{algorithm}

\begin{table*}[!t]
\centering
\small
\setlength{\tabcolsep}{4pt}
\begin{tabular}{@{}llccc@{}}
\toprule
Setting & Method & CWQ & WebQSP & GrailQA \\
\midrule
\multirow{3}{*}{\emph{LLM-only}}
& IO Prompt \cite{brown2020language} & 37.6 & 63.3 & 29.4 \\
& CoT \cite{wei2022chain} & 38.8 & 62.2 & 28.1 \\
& SC \cite{wang2023selfconsistency} & 45.4 & 61.1 & 29.6 \\
\midrule
\multirow{5}{*}{\shortstack[l]{\emph{Fine-tuned}\\\emph{KG-augmented LLMs}}}
& UniKGQA \cite{jiang2022unikgqa} & 51.2 & 79.1 & -- \\
& TIARA \cite{shu2022tiara} & -- & 75.2 & 73.0 \\
& RE-KBQA \cite{cao2023rekbqa} & 50.3 & 74.6 & -- \\
& DecAF \cite{yu2022decaf} & 70.4 & 82.1 & 68.4 \\
& RoG \cite{luo2024reasoning} & 62.6 & 85.7 & -- \\
\midrule
\multirow{5}{*}{\shortstack[l]{\emph{Prompting KG-augmented}\\\emph{LLMs (GPT-3.5/others)}}}
& KD-CoT \cite{wang2023kdcoT} & 50.5 & 73.7 & -- \\
& KB-BINDER \cite{li2023kbbinder} & -- & 74.4 & 50.6 \\
& StructGPT \cite{jiang2023structgpt} & 54.3 & 72.6 & -- \\
& ToG \cite{sun2024think} & 57.1 & 76.2 & 68.7 \\
& Plan-on-Graph \cite{chen2024plan} & 63.2 & 82.0 & 76.5 \\
\midrule
\multirow{3}{*}{\shortstack[l]{\emph{Prompting KG-augmented}\\\emph{LLMs (GPT-4)}}}
& Interactive-KBQA \cite{xiong2024interactive} & 59.2 & 72.5 & -- \\
& ToG \cite{sun2024think} & 67.6 & 82.6 & 81.4 \\
& Plan-on-Graph \cite{chen2024plan} & 75.0 & 87.3 & 84.7 \\
\midrule
\multirow{5}{*}{\shortstack[l]{\emph{Qwen3-8B methods}\\\emph{(same subset/evaluator)}}}
& ToG \cite{sun2024think} & 38.6 & 65.2 & -- \\
& Plan-on-Graph \cite{chen2024plan} & 56.8 & 66.8 & -- \\
& Qwen3-8B \cite{yang2025qwen3} & 39.2 & 63.1 & 71.4 \\
& Graph Explorer (BE) \cite{chen2026graph} & 78.4 & 86.1 & -- \\
& \textbf{ActView (Ours; FT)} & \textbf{87.5} & \textbf{92.2} & \textbf{91.3} \\
\bottomrule
\end{tabular}
\caption{Exact-match Hits@1 (\%). The first four blocks follow Plan-on-Graph \cite{chen2024plan}. Qwen3-8B CWQ/WebQSP baselines are reproductions from Graph Explorer \cite{chen2026graph}; GrailQA Qwen3-8B is evaluated in house. The final block shares fixed subsets and evaluators. BE denotes best effort.}
\label{tab:main-results}
\end{table*}

\begin{table}[!t]
\centering
\small
\begin{tabular}{@{}lr@{}}
\toprule
Method & Score \\
\midrule
BART-SPARQL \cite{cao2022kqapro} & 89.68 \\
KG-Agent \cite{jiang2025kgagent} & 92.15 \\
Fixed View & 72.5 \\
ActView (Ours) & 90.0 \\
\bottomrule
\end{tabular}
\caption{KQA Pro exact-match accuracy (\%).}
\label{tab:kqa-results}
\end{table}

\paragraph{Trajectory certification.}
Following Graph Explorer's Visibility Check \cite{chen2026graph}, every state identifier, relation, class, or attribute explicitly referenced by a target action must appear in the decision-time prompt.
A trajectory fails if this condition is violated at any step.
After active-view augmentation, we also replay the trajectory against the KG: every non-initial state identifier must be produced by an earlier action, every operation must execute successfully, and the final result must match the original executable query.
Only trajectories satisfying both conditions are retained.

ActView therefore uses the same decision-time visibility criterion as Graph Explorer; its higher pass rate comes from constructing the required view through \textsc{Expand}, rather than relaxing the certification standard.

\subsection{Policy Learning and Inference}
Let $\mathcal D_{\mathrm{cert}}$ be the set of retained certified trajectories.
For a trajectory $\tau\in\mathcal D_{\mathrm{cert}}$, $a_t$ is its target action at step $t$, $v_{\leq t}$ is the model-visible interaction context up to that step, and $\pi_\theta$ is the action policy.
We optimize
\begin{equation}
\mathcal L(\theta)
=-\sum_{\tau\in\mathcal D_{\mathrm{cert}}}\sum_t\log\pi_\theta(a_t\mid q,v_{\leq t}).
\end{equation}
At inference, the model receives only the question, initialized source results, the visible frontier, and its interaction history.
The compiler and gold executable query are absent.
\section{Related Work}
\label{sec:related}

\paragraph{Agentic KG question answering.}
Think-on-Graph performs iterative LLM-guided search \cite{sun2024think}; Reasoning on Graphs plans relation paths before retrieving grounded evidence \cite{luo2024reasoning}; DARA separates task decomposition from relation grounding \cite{fang2024dara}; and Plan-on-Graph adds adaptive planning, memory, and reflection \cite{chen2024plan}.
KG-Agent combines a tool interface, executor, and memory and tunes an agent on program-derived instructions \cite{jiang2025kgagent}; Chain-of-Relations emphasizes relation-centric exploration \cite{liu2026chain}.
Most prior KG agents focus on retrieval, path planning, or tool selection.
ActView instead addresses the post-retrieval interface: how retrieved graph state becomes usable for the next model decision.

\paragraph{Scalable graph interfaces and supervision.}
Graph Explorer checks target actions against a fixed visible view and discards unsupported trajectories.
ActView makes the view expandable and compiles the required expansion actions into supervision \cite{chen2026graph}.
\section{Experiments}
\label{sec:experiments}

We evaluate end-task accuracy, active-view ablation, cross-KG catalog portability, certified supervision recovery, context/backend-load scaling, and model-side interaction cost.

\subsection{Experimental Setup}
\label{sec:exp-setup}
\label{sec:setup}

\paragraph{Benchmarks and models.}
Following Graph Explorer \cite{chen2026graph}, we evaluate all in-house methods on the same fixed 1,000-question subsets sampled with seed 42.
This preserves question-level comparability with the prior system.
All in-house methods use exactly the same examples, answer normalization, and evaluator.
CWQ contains complex compositional questions \cite{talmor2018web}; WebQSP provides Freebase semantic parses for questions derived from WebQuestions \cite{yih2016value}; and GrailQA evaluates i.i.d., compositional, and zero-shot generalization \cite{gu2021beyond}.
KQA Pro contains 117,970 questions paired with executable KoPL programs and SPARQL queries over a dense Wikidata-derived KB \cite{cao2022kqapro}.
For controlled evaluation, we sample 1,000 questions uniformly from its official development split using seed 42 and use the same question IDs for the fixed-view and ActView settings.
Following prior KG agents, all controlled methods are initialized with the benchmark-provided topic entities linked to each question \cite{chen2026graph}.
We fine-tune Qwen3-8B \cite{yang2025qwen3} using a parameter-efficient rank-96 LoRA adapter \cite{hu2022lora} on the automatically compiled trajectories.
For KQA Pro, we randomly sample 10,000 questions from its official training split of 94,376 examples.
For GrailQA, the initial entity and class anchors are taken from the benchmark-annotated graph query.
We report this result as a schema-oracle setting; after initialization, the model uses the same ActView interface as on the other benchmarks.

\paragraph{Metrics.}
Following Plan-on-Graph \cite{chen2024plan}, we report exact-match Hits@1 on CWQ, WebQSP, and GrailQA.
For KQA Pro, we follow prior work and report exact-match accuracy.
Our Qwen3-8B methods use the same answer normalization and evaluator; invalid, unfinished, halted, or skipped trajectories are counted as incorrect.

\subsection{Comparison Methods}
\label{sec:comparison-methods}

Table~\ref{tab:main-results} compares four method families on
the Freebase benchmarks: LLM-only prompting, fine-tuned
KG-augmented models, prompting-based KG agents, and
Qwen3-8B systems.
The first four blocks cover representative published systems,
while the final block provides a focused Qwen3-8B comparison.
The final block shares fixed question subsets, answer
normalization, and evaluator.
The published Graph Explorer best-effort result is included as
a same-subset reference; Table~\ref{tab:active-view-ablation}
provides the protocol-matched system ablation.
For GrailQA, both methods use the schema-oracle initialization
described above.

Table~\ref{tab:kqa-results} extends the comparison to KQA Pro
with BART-SPARQL, KG-Agent, Fixed View, and ActView.

\subsection{Overall Performance}
\label{sec:overall}

Within the matched Qwen3-8B block,
Table~\ref{tab:main-results} shows that ActView obtains 87.5
Hits@1 on CWQ, 92.2 on WebQSP, and 91.3 on GrailQA.
Relative to Graph Explorer (BE), it improves from 78.4
to 87.5 on CWQ and from 86.1 to 92.2 on WebQSP, gains of
9.1 and 6.1 points.
The gains over the matched Plan-on-Graph results are 30.7 and
25.4 points, while those over ToG are 48.9 and 27.0 points.
Compared with untuned Qwen3-8B, the complete ActView system
improves by 48.3 points on CWQ, 29.1 on WebQSP, and
19.9 on GrailQA, where the score increases from 71.4 to 91.3.

The cross-paper rows provide a complementary comparison.
ActView is numerically above the strongest published value
shown in each column---75.0 on CWQ, 87.3 on WebQSP, and
84.7 on GrailQA---by 12.5, 4.9, and 6.6 points,
respectively.
The 91.3 GrailQA result should additionally be interpreted
under its schema-oracle initialization.

On KQA Pro, Table~\ref{tab:kqa-results} shows a 17.5-point
controlled improvement from 72.5 with Fixed View to 90.0
with ActView on identical random-1K development questions.
ActView also exceeds BART-SPARQL at 89.68 and is within
2.15 points of KG-Agent at 92.15.
Together with the controlled gain, these results support
portability to the frozen LLM-induced KQA Pro catalog.

\subsection{Active-View Interface Ablation}
\label{sec:ablation}

The end-task results evaluate the complete system.
We now test whether its central observation interface is
necessary by removing active relation exposure from both
inference and trajectory construction.
Table~\ref{tab:active-view-ablation} reports this coupled
ablation.
The comparison therefore evaluates the coupled observation
interface rather than the relation-tree data structure or the
\textsc{Expand} token in isolation.

\begin{table}[tb]
\centering
\small
\setlength{\tabcolsep}{7pt}
\begin{tabular}{llr}
\toprule
Setting & View Interface & Hits@1 \\
\midrule
ActView w/o active view & Non-expandable & 74.4 \\
ActView & Progressive \textsc{Expand} & \textbf{87.5} \\
\bottomrule
\end{tabular}
\caption{Active-view interface ablation on CWQ. Removing the
active view reverts both inference-time relation exposure and
trajectory compilation to a fixed, non-expandable interface.
The comparison therefore evaluates the coupled ActView
system rather than \textsc{Expand} in isolation. This coupled
ablation is distinct from the Graph Explorer (BE) system
reported in Table~\ref{tab:main-results}.}
\label{tab:active-view-ablation}
\end{table}

The full interface improves Hits@1 from 74.4 to 87.5, a gain
of 13.1 points.
This result supports the paper's central claim: allowing the
policy to acquire relation evidence progressively, and
compiling supervision for those acquisition decisions, is
substantially more effective than fixing the visible relation set
before the next decision is known.
\subsection{Visibility-Grounded Supervision Recovery}
\label{sec:compiler-yield}

The preceding ablation measures the coupled accuracy effect.
We next test the training-side consequence: whether executable
benchmark programs yield valid supervision under bounded
observations.

On CWQ and WebQSP, both compilers use the same source programs and certification criteria.
The fixed view rejects a trajectory when a required symbol is absent from the serialized prompt, whereas ActView first inserts the missing \textsc{Expand} actions.
Table~\ref{tab:certified-yield} reports the resulting certified yield.

Let $N_{\mathrm{source}}$ be the number of source questions with benchmark-provided executable queries, and let $N_{\mathrm{VC}\cap\mathrm{Exec}}$ be the number for which compilation produces a trajectory that passes both the Visibility Check and execution replay.
\begin{equation}
\mathrm{CertYield}
=
\frac{N_{\mathrm{VC}\cap\mathrm{Exec}}}{N_{\mathrm{source}}}.
\end{equation}

\begin{table}[tb]
\centering
\small
\setlength{\tabcolsep}{1.1pt}
\begin{tabular}{lrrrr}
\toprule
Compiler & CWQ & WQSP & GQA & KQA Pro \\
\midrule
Graph Explorer & 74.40 & 84.60 & -- & -- \\
ActView & \textbf{98.17} & \textbf{98.72} & \textbf{98.20} & \textbf{99.80} \\
\bottomrule
\end{tabular}
\caption{Certified trajectory yield (\%). A source program is retained only if every target action satisfies decision-time visibility and the full trajectory replays successfully on the KG.}
\label{tab:certified-yield}
\end{table}

ActView certifies more than 98\% of source programs across
all four benchmarks, including 99.8\% under the independently
induced KQA Pro catalog.
This shows that the interface supports high-yield trajectory
construction across both KG and catalog regimes.

\subsection{Scaling with Context Length}
\label{sec:context-budget}

A simple alternative to progressive evidence exposure is to
provide the fixed view with a larger context window.
We test this explanation by evaluating both interfaces from 4K
to 60K tokens.
For each method, we use the same trained policy and
prompt-construction rule across context budgets; a run that
exceeds the selected budget is halted and counted as incorrect.

\begin{figure}[!t]
    \centering
    \includegraphics[width=0.90\columnwidth]{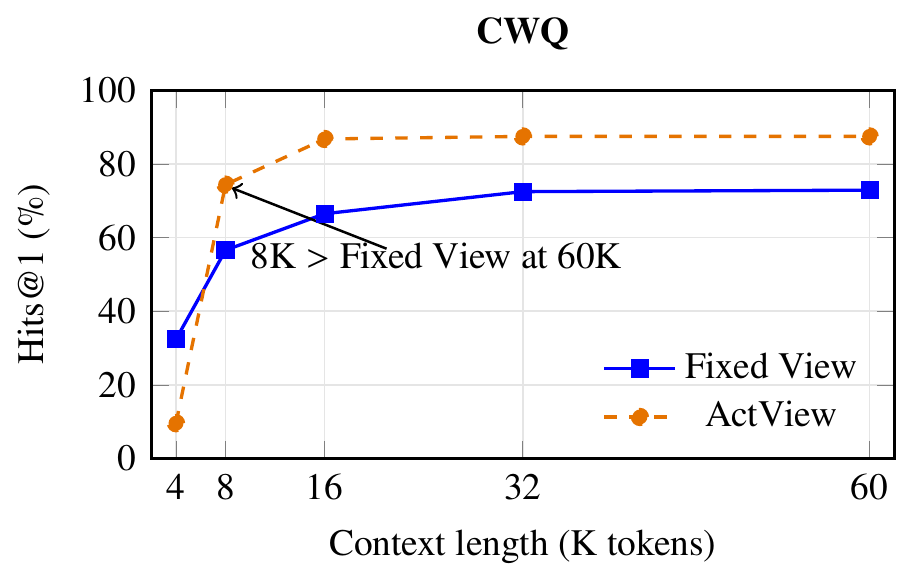}\par
    \includegraphics[width=0.90\columnwidth]{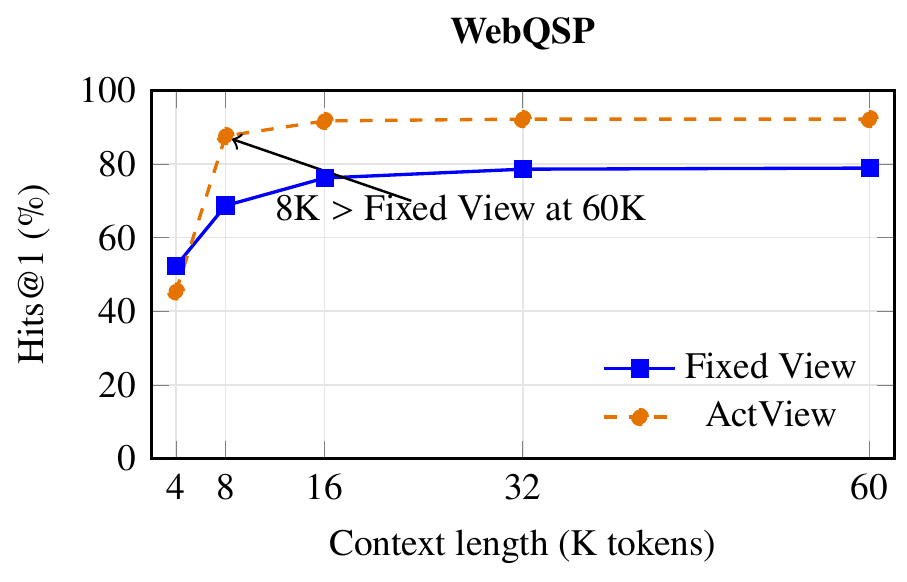}
    \caption{Hits@1 at different context lengths. ActView surpasses the fixed-view baseline from 8K onward and approaches saturation by 16K.}
    \label{fig:context-scaling}
\end{figure}

Figure~\ref{fig:context-scaling} shows the resulting scaling curves.
If raw context capacity were sufficient, the fixed-view baseline should largely close the gap when its budget increases to 60K tokens.
Instead, ActView at 8K already exceeds the fixed view at 60K on both datasets, and its performance nearly saturates by 16K.

The result shows that the problem is not only how many tokens the model receives, but how the available context is allocated.
A longer fixed serialization continues to expose relations chosen before the model's current decision is known.
ActView instead spends the available observation budget on branches selected by the policy.
The persistent gap at 60K therefore supports policy-controlled evidence exposure rather than a capacity-only explanation.

\subsection{Scaling with Backend Retrieval Load}
\label{sec:retrieval-load}

The observation--execution gap predicts two scaling effects.
Broader relation inventories should increase evidence omission
by enlarging the candidate set, whereas larger intermediate
entity sets should increase execution distortion because less
of the complete result can be serialized.
We test these effects separately.

To measure retrieval load independently of either model, we deterministically replay each benchmark-provided gold executable query. At every step, before relation grouping, member sampling, or prompt serialization, we record the complete candidate relation set $\mathcal R^{\mathrm{gold}}_t(q)$ and the complete intermediate entity set $S^{\mathrm{gold}}_t(q)$. We define
\begin{equation}
R(q)=\max_t |\mathcal R^{\mathrm{gold}}_t(q)|,
\qquad
N(q)=\max_t |S^{\mathrm{gold}}_t(q)|.
\label{eq:backend-load}
\end{equation}
The workload subset contains questions whose gold query can be replayed with complete structured logs. Thus, $R(q)$ and $N(q)$ measure the size of the backend state along the gold reasoning path rather than the amount of information shown to either model. Table~\ref{tab:retrieval-load} reports performance on nested high-load slices defined by these two quantities.

\begin{table}[tb]
\centering
\small
\setlength{\tabcolsep}{1.4pt}
\begin{tabular}{@{}lrrrr@{}}
\toprule
CWQ slice & Size & Fixed & ActView & $\Delta$ \\
\midrule
Rel. 20\% ($R\!\ge\!214$) & 20.0 & 69.4 & 91.3 & +21.9 \\
Rel. 10\% ($R\!\ge\!261$) & 10.1 & 63.6 & 91.9 & +28.3 \\
Rel. 5\% ($R\!\ge\!303$) & 5.0 & 61.2 & 95.9 & +34.7 \\
Node 20\% ($N\!\ge\!23$) & 20.3 & 46.7 & 90.5 & +43.7 \\
Node 10\% ($N\!\ge\!65$) & 10.0 & 30.6 & 85.7 & +55.1 \\
Node 5\% ($N\!\ge\!191$) & 5.0 & 6.1 & 89.8 & \textbf{+83.7} \\
\midrule
WebQSP slice & Size & Fixed & ActView & $\Delta$ \\
\midrule
Rel. 20\% ($R\!\ge\!148$) & 20.3 & 88.0 & 97.6 & +9.6 \\
Rel. 10\% ($R\!\ge\!215$) & 9.9 & 86.9 & 96.7 & +9.8 \\
Rel. 5\% ($R\!\ge\!260$) & 4.9 & 83.3 & 96.7 & +13.3 \\
Node 20\% ($N\!\ge\!14$) & 20.0 & 59.3 & 94.3 & +35.0 \\
Node 10\% ($N\!\ge\!44$) & 9.9 & 37.7 & 91.8 & +54.1 \\
Node 5\% ($N\!\ge\!122$) & 5.0 & 25.8 & 83.9 & \textbf{+58.1} \\
\bottomrule
\end{tabular}
\caption{Hits@1 on nested slices of increasing backend retrieval load. Size is the percentage of the corresponding gold-query workload subset. $R(q)$ stresses decision-time relation selection, whereas $N(q)$ stresses preservation of complete intermediate state.}
\label{tab:retrieval-load}
\end{table}

Relation width $R(q)$ stresses decision-time relation selection.
As $R(q)$ increases, the gap grows from 21.9 to 34.7 points on CWQ and from 9.6 to 13.3 points on WebQSP, supporting ActView's coarse-to-fine relation exposure.

Intermediate-set size $N(q)$ stresses preservation of complete backend state.
In the top-5\% slices, ActView leads by 83.7 points on CWQ and 58.1 points on WebQSP, supporting state identifiers and exact execution over complete intermediate results whose members are not serialized into the prompt.

\subsection{Model-Side Interaction Cost}
\label{sec:efficiency}

Progressive exposure adds model decisions and could
substantially increase inference cost.
We therefore compare the number and token cost of all
model-emitted actions under the same accounting.
Table~\ref{tab:interaction-cost} reports this comparison.
ActView uses more actions per question, increasing from 8.26 to 13.84 on CWQ and from 5.89 to 9.23 on WebQSP.
However, input tokens per action decrease by 43.2\% and 45.1\%, reducing cumulative tokens per question by 5.1\% and 14.1\%, respectively.
Progressive expansion therefore trades one broad, context-heavy decision for more short, targeted decisions without increasing cumulative token usage.
This analysis does not measure wall-clock latency.

\begin{table}[!t]
\centering
\small
\setlength{\tabcolsep}{1.2pt}
\begin{tabular}{@{}llrrrr@{}}
\toprule
Data & Method & Act./Q & In/Act. & Out/Act. & Total/Q \\
\midrule
\multirow{2}{*}{CWQ}
& Graph Expl. & 8.26 & 6,291.54 & 66.82 & 52,495 \\
& ActView & 13.84 & 3,574.81 & 27.26 & 49,835 \\
\midrule
\multirow{2}{*}{WebQSP}
& Graph Expl. & 5.89 & 5,907.85 & 102.37 & 35,370 \\
& ActView & 9.23 & 3,245.37 & 47.81 & 30,393 \\
\bottomrule
\end{tabular}
\caption{Controlled comparison of model-side interaction cost between ActView and Graph Explorer.}
\label{tab:interaction-cost}
\end{table}

\section{Limitations}
\label{sec:limitations}

\methodname{} currently assumes access to benchmark-provided executable queries, such as SPARQL, from which we synthesize interaction trajectories for supervised fine-tuning, as well as a deterministic KG backend capable of preserving and replaying intermediate expressions.
Deploying \methodname{} on a new KG additionally requires constructing a relation tree over the target schema.
Our current policy is trained only with supervised fine-tuning on these synthesized trajectories.
Future work could use the same trajectories to train a reward model and optimize the policy with reinforcement learning, potentially improving generalization beyond the supervised training distribution.
\section{Conclusion}
\label{sec:conclusion}

ActView bridges bounded model observations and complete KG execution.
It lets the policy progressively expose relation evidence while executing selected operations over complete backend results.
Its compiler augments existing operation plans with grounded \textsc{Expand} actions, recovering supervision rejected by fixed views.
Across experiments, its advantage grows as context becomes shorter and backend load increases, without increasing cumulative token usage.
The KQA Pro results further show that the same interface supports a frozen LLM-induced catalog rather than relying on Freebase-specific hierarchical identifiers.

\bibliography{actview_refs}

\end{document}